\documentclass[letterpaper]{article}
\usepackage{aaai2027}

\usepackage[hyphens]{url}  
\usepackage{graphicx} 
\usepackage{natbib}  
\usepackage{caption} 
\usepackage{booktabs}

\usepackage{amsmath}
\usepackage{amsthm}
\usepackage{amssymb}
\usepackage{xspace}
\usepackage{cleveref}
\usepackage{multirow}

\usepackage{tikz}
\usetikzlibrary{calc}
\usetikzlibrary{shapes.geometric,shapes.misc}
\usetikzlibrary{arrows.meta,positioning,fit,backgrounds}

\usepackage{algorithm}
\usepackage{algorithmicx}
\usepackage[noend]{algpseudocode}
\algrenewcommand\alglinenumber[1]{\scriptsize #1:}
\algrenewcommand\algorithmicindent{1.0em}

\makeatletter
\ifthenelse{\equal{\ALG@noend}{t}}%
  {\algtext*{EndDataStructure}}
  {}%
\makeatother
\MakeRobust{\Call}

\algnewcommand\True{\textbf{true}}
\algnewcommand\False{\textbf{false}}
\algnewcommand\Yield[1]{\textbf{yield}\ #1}
\newcommand{\algsetstretch}{\linespread{.9}\selectfont}

\makeatletter
\let\OldStatex\Statex
\renewcommand{\Statex}[1][3]{%
  \setlength\@tempdima{\algorithmicindent}%
  \OldStatex\hskip\dimexpr#1\@tempdima\relax}
\makeatother

\graphicspath{{appendix/appendix_plots/}}
\usepackage{dblfloatfix}
\copyrighttext{Extended version of the paper published in Proc.\ of AAAI-27.\newline Copyright \copyright\space 2027, AAAI (www.aaai.org), under the CC BY 4.0 license: https://creativecommons.org/licenses/by/4.0/.}

\title{Learning to Prune: Lifted DFAs for Automated Temporal Planning\\(Extended Version)}

\author{
    Kush Grover\textsuperscript{\rm 1}\equalcontrib,
    Alessandro La Farciola\textsuperscript{\rm 1}\equalcontrib,
    Mattia Guiotto\textsuperscript{\rm 2},
    Nicola Saccomanno\textsuperscript{\rm 2},
    Andrea Micheli\textsuperscript{\rm 1}
}
\affiliations{
    \textsuperscript{\rm 1}Fondazione Bruno Kessler, Trento, Italy\\
    \textsuperscript{\rm 2}University of Udine, Udine, Italy\\
    kgrover@fbk.eu, alafarciola@fbk.eu, guiotto.mattia@spes.uniud.it, nicola.saccomanno@uniud.it, amicheli@fbk.eu
}

\makeatletter
\newcommand{\doublehat}[1]{%
\begingroup%
  \let\macc@kerna\z@%
  \let\macc@kernb\z@%
  \let\macc@nucleus\@empty%
  \hat{\mathchoice%
    {\raisebox{.2ex}{\vphantom{\ensuremath{\displaystyle #1}}}}%
    {\raisebox{.2ex}{\vphantom{\ensuremath{\textstyle #1}}}}%
    {\raisebox{.16ex}{\vphantom{\ensuremath{\scriptstyle #1}}}}%
    {\raisebox{.14ex}{\vphantom{\ensuremath{\scriptscriptstyle #1}}}}%
    \smash{\hat{#1}}}%
\endgroup%
}
\makeatother

\newcommand{\deftitle}[1]{\textbf{#1}\xspace}
\newcommand{\tuple}[1]{\ensuremath{\langle #1 \rangle}\xspace}

\newcommand{\rstart}{\textsc{Start}\xspace}
\newcommand{\rend}{\textsc{End}\xspace}

\newcommand{\tamerlite}{\textsc{TamerLite}\xspace}

\newcommand{\action}{\ensuremath{\texttt{a}}\xspace}

\newcommand{\majsp}{\ensuremath{\textsc{MAJSP}}\xspace}

\newcommand{\hadd}{\ensuremath{h_\mathit{{add}}}\xspace}

\newcommand{\hmax}{\ensuremath{h_\mathit{{max}}}\xspace}

\newcommand{\lift}{\mathrm{lift}}
\newcommand{\args}{\mathrm{args}}

\newcommand{\type}[1]{\ensuremath{\mathsf{#1}}}
\newcommand{\set}{\mathrm{set}}
\newcommand{\byst}[1]{\ensuremath{\overline{\type{#1}}}}
\newcommand{\anon}{\ensuremath{\texttt{\_}}}
\newcommand{\trace}{\ensuremath{\sigma}\xspace}

\newcommand{\se}{\ensuremath{\mathcal{\eta}}\xspace}
\newcommand{\bound}{\ensuremath{\beta}\xspace}

\newcommand{\ctup}{\ensuremath{\bar{c}}\xspace}
\newcommand{\celem}[1]{\ensuremath{c_{#1}}\xspace}

\newtheorem{definition}{Definition}

\begin{document}

\maketitle

\begin{abstract}
Automated planning is a foundational area of AI whose goal is domain-independent problem solving. This generality comes at a cost: scalability is a long-standing issue. A recent trend addresses it by using machine learning to automatically specialize planners for a given domain, typically by learning search guidance such as heuristics or ranking functions.

In this paper, we propose a framework that instead learns pruning rules, expressed as collections of Deterministic Finite Automata (DFA), from a dataset of plans and ``bad'' traces.
We introduce two object-abstractions that let us learn and monitor a set of DFAs at the lifted level, generalizing to an arbitrary number of objects. Our approach is defined for temporal numeric planning
and builds on standard automata-learning techniques. Experiments demonstrate its effectiveness across a variety of benchmarks.
\end{abstract}

\section{Introduction}

Automated planning is the problem of synthesizing a \emph{plan}, i.e., a
sequence of actions that drives a system from a given initial state to a
desired goal state, given a model of the environment and of the actions that
induce transitions between states \cite{Ghallab04}.
In \emph{classical planning}, states are represented as assignments to a
finite set of propositions, actions are instantaneous and deterministically
modify these propositions; a plan is simply a finite sequence of actions.
In this paper, we consider the more expressive setting of
\emph{temporal (numeric) planning}, which generalizes classical planning along
two orthogonal dimensions: the state representation is extended with \emph{numeric fluents}, and actions become \emph{durative}, spanning time
intervals with conditions and effects defined at specific time points, including temporal constraints and concurrency \cite{pddl21,tamer}.

Despite decades of research, planning remains a challenging problem due to the combinatorial explosion of the search space, and scalability is still a major limiting factor for domain-independent planners. 
One promising approach to handle this problem is to specialize planners for a domain of interest: if domain knowledge is provided, planners can exploit it to accelerate the synthesis process.
Different types of knowledge can be learned to this end: policies \cite{delaRosaJAIR11, geffner-gnn}, macro-actions \cite{ColesS07,LaFarciola25ECAI}, and heuristics or ranking functions \cite{Brugnara25, ChenNeurips}.
Moreover, representing this learned knowledge in a lifted way that generalizes to problem instances with arbitrary numbers of objects remains a key challenge.

While such knowledge guides the search toward promising directions, a complementary approach is learning to prune the search space \cite{Krajnansky14, delaRosaPAL11}.
In this paper, we propose a framework for learning pruning rules, represented as collections of Deterministic Finite Automata (DFAs), from a dataset of positive and negative traces, such as sequences of ground actions that do or do not lead to a goal state.
The key intuition is that many undesirable execution patterns, such as those leading to dead ends or containing redundant actions that degrade plan quality, can be characterized by regular languages over action sequences.
To preserve a lifted representation, we abstract these traces into object-independent words using two different abstractions: a \emph{monolithic} abstraction, which retains only the sequence of lifted action names, and a \emph{decomposed} abstraction, which focuses on a selected tuple of object types (called \emph{profile}) and projects each trace onto the steps involving a corresponding tuple of concrete objects. 
We then apply the off-the-shelf RPNI automata-learning algorithm to the resulting datasets with the labels inverted, such that the learned automata accept precisely the traces classified as bad.
During planning, we instantiate the learned automata over the objects of the test instance according to the right profile, and monitor them alongside a heuristic-search planner, pruning a search node as soon as any automaton reaches an accepting state.
A recent work \cite{Guiotto26IPS} learns DFAs from traces and monitors them during search, but over ground actions, so the automata do not transfer to instances with more objects. The data augmentation and the lifted abstractions are novel and target generalization to instances of arbitrary size.

Finally, experiments on temporally expressive benchmarks show the effectiveness and generalization capability of our approach in different case studies, especially with the decomposed abstraction for certain chosen profiles.

\section{Related Work}

Learning domain knowledge to guide domain-independent planners is a very active research area, aiming to learn from training problems to scale planning to problems of arbitrary size \cite{chen_survey}. Much work learns policies or heuristics deciding which action to try next \cite{delaRosaJAIR11, geffner-gnn, ChenNeurips, Brugnara25}, or \emph{macro-actions} acting as shortcuts toward promising regions, in both classical \cite{ColesS07, Chrpa} and temporal planning \cite{LaFarciola25AAAI, LaFarciola25ECAI}: these approaches reduce the distance to the goal at the cost of enlarging the search space.

Dually, other approaches mitigate the combinatorial explosion by learning where \emph{not} to go, either implicitly, by focusing the search on promising directions (\emph{helpful actions} in FF \cite{hff_JAIR}, \emph{preferred operators} in Fast Downward \cite{FD06} and LAMA \cite{LAMA-planner}), or explicitly, via temporal-logic control knowledge constraining trajectories \cite{Bacchus00} and plan constraints \cite{pddl3}.

Closer to our setting, some works synthesize \emph{pruning rules} to be exploited at planning time: LTL domain control rules for TLPlan \cite{delaRosaPAL11}, LTL-f formulas generalizing landmarks as trajectory constraints for optimal planning \cite{SimonR15}, and datalog-style rules associating each action schema with conjunctive conditions identifying when applying it is \emph{bad} \cite{Krajnansky14}. We differ in two respects. 
First, our target setting is temporal planning, for which, to the best of our knowledge, the only prior work is the recent work \cite{Guiotto26IPS}, discussed above.
Second, these approaches learn formulas reasoning over the predicate assignment of a single state, whereas we learn a collection of Deterministic Finite Automata (DFAs) discriminating ``good'' from ``bad'' \emph{traces}, i.e., sequences of actions. This is particularly important in temporal planning, where the same state may be reached at different times, so the information relevant for pruning may depend crucially on the sequence of actions leading to it. Learning interpretable classifiers of traces, as DFAs \cite{DFA-classifier} or in First-Order Temporal Logic \cite{Lequen}, is methodologically close to our automata-learning procedure, but targets agent behaviour and goal recognition rather than search-space pruning.

Finally, our \emph{decomposed abstraction} (see the ``Lifted Abstraction'' subsection) shares the intuition of \emph{factored planning} \cite{AmirE03, BrafmanDomshlak06, BrafmanDomshlak08, NissimBrafman14}, which decomposes a planning domain into weakly interacting components that can be solved (semi-)independently, and is especially effective in multi-agent settings, where each agent naturally induces its own component.

\section{Preliminaries}

\paragraph{Temporal Planning }

We begin by formalizing the temporal planning problem addressed in this work. We consider temporal planning with \emph{Intermediate Conditions and Effects} (ICE) \cite{tamer}, where conditions and effects may occur at any time during an action. 

A \deftitle{term} $t$ is either an object $o$ or a variable $v$, and an \deftitle{atom} is an expression $p(t_1, \ldots, t_n)$ where $p$ is a predicate with arity $n$ and $t_1, \ldots, t_n$ are terms; we call it \deftitle{ground} if all $t_i$ are objects and \deftitle{lifted} if at least one $t_i$ is a variable.

A (durative) \deftitle{action schema} \action of arity $n$ is a tuple $\tuple{ d^{min}_{\action}, d^{max}_{\action}, C_{\action}, E^+_{\action}, E^-_{\action}, \vec{v}_{\action}, \vec{\tau}_{\action}}$ of minimal and maximal durations $d^{min}_{\action}, d^{max}_{\action} \in \mathbb{Q}_{>0}$, timed conditions $C_{\action}$, timed add and delete effects $E^+_{\action}, E^-_{\action}$, a vector $\vec{v}_{\action}$ of $n$ distinct variables, and a \deftitle{type signature} $\vec{\tau}_{\action} \in T^n$ assigning type $\vec{\tau}_{\action}[i]$ to variable $\vec{v}_{\action}[i]$, where $T$ is the set of domain types.
Each effect occurs at a time point and each condition must hold over a time interval, with time points expressed relative to the action's start or end.

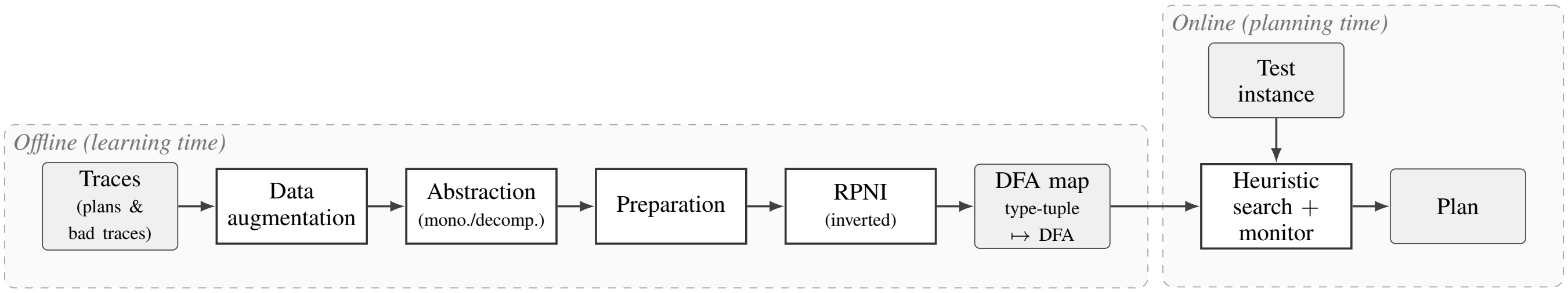
\begin{figure*}[t]
\centering
\resizebox{\textwidth}{!}{%
\begin{tikzpicture}[
    node distance=5mm and 5mm,
    every node/.style={font=\footnotesize},
    artifact/.style={
        rounded corners=2pt, draw=black!70, fill=black!6,
        text width=16mm, align=center, inner sep=3pt, minimum height=10mm},
    opstep/.style={
        draw=black!80, fill=white, thick,
        text width=18mm, align=center, inner sep=3pt, minimum height=10mm},
    arr/.style={-{Latex[length=2mm]}, thick, black!75},
]
\node[artifact] (traces) {Traces\\{\scriptsize (plans \& bad traces)}};
\node[opstep, right=of traces] (aug) {Data augmen\-tation};
\node[opstep, right=of aug] (abs) {Abstraction\\{\scriptsize (mono./decomp.)}};
\node[opstep, right=of abs] (prep) {Preparation};
\node[opstep, right=of prep] (rpni) {RPNI\\{\scriptsize (inverted)}};
\node[artifact, right=of rpni] (map) {DFA map\\{\scriptsize type-tuple $\mapsto$ DFA}};

\draw[arr] (traces) -- (aug);
\draw[arr] (aug) -- (abs);
\draw[arr] (abs) -- (prep);
\draw[arr] (prep) -- (rpni);
\draw[arr] (rpni) -- (map);

\node[opstep, right=12mm of map] (mon) {Heuristic search $+$ monitor};
\node[artifact, above=6mm of mon] (test) {Test instance};
\node[artifact, right=of mon] (plan) {Plan};

\draw[arr] (map) -- (mon);
\draw[arr] (test) -- (mon);
\draw[arr] (mon) -- (plan);

\begin{scope}[on background layer]
    \node[fit=(traces)(map), inner sep=5mm, draw=black!35, dashed,
          rounded corners, fill=black!2, label={[anchor=north west,
          font=\footnotesize\itshape, black!55]north west:Offline (learning time)}] {};
    \node[fit=(test)(mon)(plan), inner sep=5mm, draw=black!35, dashed,
          rounded corners, fill=black!2, label={[anchor=north west,
          font=\footnotesize\itshape, black!55]north west:Online (planning time)}] {};
\end{scope}
\end{tikzpicture}%
}
\caption{Overview of our pipeline. Steps are drawn as sharp-cornered white boxes and artifacts as rounded shaded boxes. The abstracted dataset(s) and the DFA map are collections whose size is $1$ (monolithic abstraction, keyed by the empty tuple) or $|\Theta|$ (decomposed abstraction, one dataset/DFA per type-tuple in the chosen set of profiles $\Theta$).}
\label{fig:pipeline}
\end{figure*}

Given an action schema \action of arity $n$ and a vector of $n$ terms $\vec{t}$, an (instantiated) \deftitle{action}, written $\action(\vec{t})$, is identified with the pair $\tuple{\action, \vec{t}}$; its semantic content is the tuple $\tuple{d^{min}_{\action}, d^{max}_{\action}, C_{\action}, E^+_{\action}, E^-_{\action}}$ where for any atom included in the definition of \action each variable $\vec{v}_{\action}[i]$ is substituted with $\vec{t}[i]$. We call it \deftitle{ground action} if all $t_i$ are objects (written $a(\vec{o})$), \deftitle{lifted action} if at least one $t_i$ is a variable.

\noindent
Since we retain the originating schema and terms, from a ground action $a = \action(\vec{o})$ we recover its \deftitle{lifted action} $\lift(a) = \action$ and its \deftitle{object tuple} $\args(a) = \vec{o}$. In this paper only lifted atoms whose terms are all variables appear, so we simply write $\action(\vec{v})$ for a lifted action.

\begin{definition}
  \label{def:tempdomain}
  A \deftitle{temporal planning domain} is a tuple $ \tuple{T, P, A}$ where
  $T$ is a finite set of types,
  $P$ is a finite set of predicates,
  $A$ is a finite set of (durative) action schemata.
  Moreover, every action schema in $A$ contains only predicates included in $P$ in its conditions and effects, and its type signature ranges over $T$.
\end{definition}
\noindent
A \deftitle{temporal planning problem} is in turn a tuple $\tuple{O, type, I, G}$ where $O$ is a finite set of objects $o_i$, $type : O \to T$ assigns a type to each object, and $I$ and $G$ are sets of ground atoms over predicates in $P$.
We write $o : \tau$ when object $o$ has type $\tau$, i.e., $type(o) = \tau$, and extend this notation component-wise to tuples: $\tuple{o_1, \ldots, o_m} : \tuple{\tau_1, \ldots, \tau_m}$ iff $o_i : \tau_i$ for all $i$.
Given a domain and a problem, we obtain all the \emph{well-typed} ground actions, i.e., every $a(\vec{o})$ instantiating an action schema \action with objects $\vec{o} \in O^n$ such that $\vec{o} : \vec{\tau}_{\action}$.

A \deftitle{temporal plan} $\pi$ for a domain $\tuple{T, P, A}$ and a problem $\tuple{O, type, I, G}$ is a set of tuples $\{ \tuple{a_1(\vec{o}_1), t_1, d_1}, \ldots, \tuple{a_n(\vec{o}_n), t_n, d_n} \}$, where each $a_i(\vec{o}_i)$ is a ground action, $t_i \in \mathbb{Q}_{\geq 0}$ is its start time, and $d_i \in \mathbb{Q}_{>0}$ is its duration.
For brevity, we do not formalize the semantics of this planning model (details can be found in
\cite{tamer}
and in \cite{GiganteMMS22}), but intuitively one can simulate a temporal plan by considering all the effects induced by the action instances in the plan and their timings: each effect changes the value of its fluent at that time and other fluents are left unchanged. The plan is valid if in the simulation, each condition of every plan action is satisfied and the goal is reached at the end.

A common approach to solving temporal planning problems is heuristic search combined with a symbolic representation of time. First introduced in \cite{crikey} and adopted by many planners (e.g., POPF \cite{popf}, TAMER \cite{tamer}), this approach decomposes ground actions into ``events'' and searches over their orderings, using symbolic timing constraints to ensure temporal feasibility.
Given a ground action $a$, its \deftitle{events} (also called ``happenings'') are its starting point $\rstart(a)$, its ending point $\rend(a)$, and every intermediate time point at which one of its conditions or effects occurs.
We assume that the events of $a$ are totally ordered, written $events(a) = \tuple{e^a_1, \ldots, e^a_k}$; 
if they are not, the planning problem can be compiled in an equivalent form where they are, at the cost of adding actions. Details can be found in \cite{tamer}.

A \deftitle{sequence of events} is $\se = \tuple{e_1, \ldots, e_n}$, where each $e_i$ is an event of some ground action, denoted $action(e_i)$. For the technique presented in this paper, we can forget about the specific events and simply transform them into the sequence of actions each event belongs to.

\begin{definition}
    \label{def:trace}
    Given a sequence of events $\se$, the corresponding \deftitle{trace} is $\trace(\se) = \tuple{action(e_i) \mid e_i \in \se}$.
\end{definition}

\noindent
Therefore, a trace is a sequence of ground actions representing either a complete plan or a path through the search tree, possibly ending with actions that have been started but not yet ended.
We extend $\lift$ pointwise to traces, so that $\lift(\sigma) = \tuple{\lift(a) \mid a \in \sigma}$ is its sequence of lifted actions.
In particular, every temporal plan $\pi$ induces the sequence of events obtained by sorting the 
events of its ground actions by their times, 
and hence a corresponding trace.

Under the \emph{non-self-overlapping} semantics, where two instances of the same ground action never overlap in time, representing a trace as a sequence of actions loses no information about the underlying sequence of events: 
an occurrence of $a$ denotes $\rstart(a)$ if $a$ is not running, and otherwise the event of $a$ that follows the one denoted by its previous occurrence.
We adopt this semantics, as self-overlapping is rarely used in practice~\cite{fox_commentary}, makes temporal planning undecidable in general~\cite{GiganteMMS22}, and would complicate the formalization with little practical benefit.

\paragraph{Learning Deterministic Finite Automata}

\begin{definition}
    A \deftitle{deterministic finite automaton (DFA)} is a tuple
    $\mathcal{A}=(Q,\Sigma,\delta,q_0,F)$
    where:
    $Q$ is a finite set of states,
    $\Sigma$ is a finite alphabet,
    $\delta: Q\times\Sigma\rightarrow Q$ is the transition function (possibly partial),
    $q_0\in Q$ is the initial state,
    $F\subseteq Q$ is the set of accepting states.
    The language recognized by $\mathcal{A}$ is denoted by $L(\mathcal{A})$.
\end{definition}

We learn DFAs from labelled examples using the \deftitle{Regular Positive and Negative Inference (RPNI)} algorithm \cite{RPNI:OncinaGarcia92, delaHiguera10}.
RPNI takes as input a finite sample of strings partitioned into positive and negative examples and returns a DFA consistent with the sample, i.e., accepting every positive and rejecting every negative example. It operates by \emph{state merging}: starting from the prefix-tree acceptor of the whole sample (both positive and negative examples), it greedily merges pairs of states as long as no negative example becomes accepted, running in polynomial time in the size of the sample. 
Since merges only redirect transitions, every example keeps a run in the returned DFA, whose transition function may be partial. 
Given a characteristic sample of the target language, RPNI identifies it in the limit, which makes it a natural choice when a DFA must be inferred from observed positive and negative behaviours.
\section{Learning of DFA Pruning Rules}
\label{sec:pipeline}

We learn pruning rules for a given distribution of planning problems from a
dataset of training instances over a common domain, together with a dataset of
\emph{traces} (in the sense of \Cref{def:trace}) partitioned into \emph{positive} ones, i.e., plans, and \emph{negative} ones, i.e., traces that are either
sub-optimal or that do not reach the goal.

\Cref{fig:pipeline} depicts the
resulting pipeline. Offline (left band), three steps turn this input into a
finite map from tuples of types to DFAs: \emph{data augmentation} enriches the
scarce initial traces, \emph{lifted abstraction} (in a \emph{monolithic} or a
\emph{decomposed} variant) makes them object-independent, producing one dataset per tuple of types, and \emph{preparation} feeds each
dataset to the RPNI automata-learning algorithm with \emph{inverted} labels, so
that each learned DFA accepts exactly the behaviours to prune. Online (right
band), a heuristic-search planner instantiates this map on the objects of a test
instance and monitors the automata to prune its search, as described in the next
section. We now present the three offline steps.

\subsection{Data Augmentation}
\label{sec:augmentation}

The initial dataset may contain few traces per training instance. To obtain more positive and, especially, negative traces, we explore the states close to the known plans with an admissible heuristic. This search finds alternative plans and identifies nearby traces that cannot be completed into a plan as short as the best known one.

We process each training instance independently. 
Let \bound be the length (number of events) of the shortest positive trace known for the instance. We label a trace as \emph{negative} if it cannot be extended to a plan with at most \bound events.
We fix an admissible heuristic $h$, i.e.,
one that never overestimates the number of events still needed to reach the
goal. 
We rely on \emph{domain-independent} admissible heuristics, which are automatically derived
from the problem description itself and thus require no domain-specific
engineering; in our experiments we use \hmax~\cite{BonetG01}.

Given a search state $s$, we write $\mathit{Succ}(s)$ for the set of states
obtained by applying to $s$ each event applicable in $s$.
For each positive trace $\sigma$ of the instance, we simulate it to obtain the
sequence of search states it visits, $\tuple{s_0, s_1, \ldots,  s_n}$, where
$s_0$ is the initial state and $s_n$ is a goal ($n = \bound$). 
We then define the \emph{frontier} of $\sigma$ as $F(\sigma) = \bigcup_{i=0}^{n-1} \mathit{Succ}(s_i) \setminus
\{s_0, \dots, s_n\}$, i.e., the states that can be reached with one event from a state of $\sigma$ but that are not on $\sigma$. Let $F$ be the union of $F(\sigma)$ over all positive traces of the instance.

We then run a single A$^\star$ search \cite{HartNR68}, with a time limit,
whose open list initially contains all states of $F$ (instead of only the
initial state). Each $s \in F$ keeps its cost $g(s)$, i.e., the number of
events on the path from $s_0$ that generated it, and has priority
$f(s) = g(s) + h(s)$. The search then expands states in order of $f$, as in
standard A$^\star$, with two differences:
\begin{itemize}
  \item Whenever A$^\star$ expands a goal state, the path from $s_0$ to that
  state is a plan: the corresponding trace $\sigma_{new}$ is added to the set of
  positive traces. Its siblings are generated by the search itself, so
  $F(\sigma_{new})$ is not computed separately.
  \item Whenever a generated state $s$ has $f(s) = g(s) + h(s) >
  \bound$, admissibility guarantees that 
  no extension of the path to $s$ is a plan with at most $\beta$ events.
  We add the trace of this path to the negative traces and do not insert $s$ in the open list.
  This bound also keeps the search finite and focused on the neighborhood of the known plans.
\end{itemize}
The search terminates when the open list is exhausted or the time budget is
spent. Every instance thus contributes, in addition to its original plans, the
alternative plans found around them and the certified-bad detours pruned by the
bound, substantially enlarging the training set fed to the abstraction step.

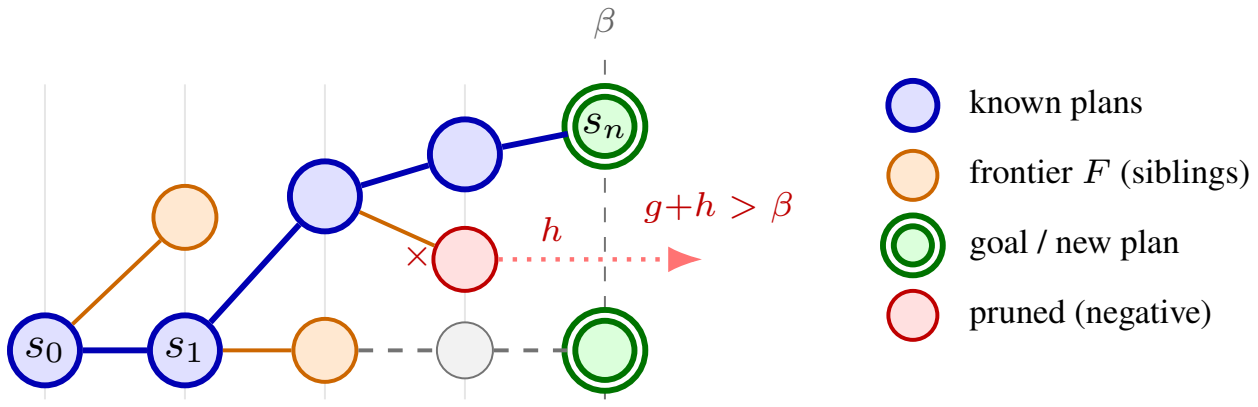
\begin{figure}[t]
\centering
\resizebox{\columnwidth}{!}{\begin{tikzpicture}[
    >=Latex,
    every node/.style={font=\footnotesize},
    x=1.0cm, y=1.0cm,
    trace/.style={circle, draw=blue!70!black, very thick, fill=blue!12,
        minimum size=5mm, inner sep=0pt},
    goal/.style={circle, draw=green!45!black, very thick, fill=green!14,
        double, double distance=1pt, minimum size=5mm, inner sep=0pt},
    front/.style={circle, draw=orange!80!black, thick, fill=orange!18,
        minimum size=4.5mm, inner sep=0pt},
    expl/.style={circle, draw=black!55, fill=black!5,
        minimum size=4mm, inner sep=0pt},
    neg/.style={circle, draw=red!75!black, thick, fill=red!12,
        minimum size=4.5mm, inner sep=0pt},
    tedge/.style={blue!70!black, very thick},
    fedge/.style={orange!80!black, thick},
    aedge/.style={black!55, thick, dashed},
]

\foreach \d in {0,1,2,3} \draw[black!10] (\d,-0.35) -- (\d,1.9);
\draw[dashed, black!55] (4,-0.35) -- (4,2.1)
    node[above, black!60, font=\scriptsize] {\bound};

\node[trace] (s0) at (0,0) {$s_0$};
\node[trace] (s1) at (1,0) {$s_1$};
\draw[tedge] (s0) -- (s1);
\node[trace] (a2) at (2,1.1) {};
\node[trace] (a3) at (3,1.4) {};
\node[goal]  (aG) at (4,1.6) {$s_n$};
\draw[tedge] (s1) -- (a2);
\draw[tedge] (a2) -- (a3);
\draw[tedge] (a3) -- (aG);

\node[front] (f0) at (1,0.95)  {};  
\node[front] (f1) at (2,0.0)   {};  
\draw[fedge] (s0) -- (f0);
\draw[fedge] (s1) -- (f1);

\node[expl] (e1) at (3,0.0) {};
\node[goal] (g1) at (4,0.0) {};
\draw[aedge] (f1) -- (e1);
\draw[aedge] (e1) -- (g1);

\node[neg] (p1) at (3,0.65) {};      
\draw[fedge] (a2) -- (p1);
\node[red!75!black] at ($(p1) + (-0.34,0.02)$) {\scriptsize$\times$};
\draw[red!55, dotted, line width=0.9pt, ->] (p1) -- (4.7,0.65);
\node[red!75!black, font=\scriptsize] at (3.62,0.87) {$h$};
\node[red!75!black, font=\scriptsize, anchor=west] at (4.15,1.02)
    {$g{+}h > \bound$};

\begin{scope}[shift={(6.2,1.75)}]
  \node[trace, minimum size=3.5mm] (l1) at (0,0) {};
  \node[anchor=west, font=\scriptsize] at (0.28,0) {known plans};
  \node[front, minimum size=3.5mm] (l2) at (0,-0.5) {};
  \node[anchor=west, font=\scriptsize] at (0.28,-0.5) {frontier $F$ (siblings)};
  \node[goal, minimum size=3.5mm] (l3) at (0,-1.0) {};
  \node[anchor=west, font=\scriptsize] at (0.28,-1.0) {goal / new plan};
  \node[neg, minimum size=3.5mm] (l4) at (0,-1.5) {};
  \node[anchor=west, font=\scriptsize] at (0.28,-1.5) {pruned (negative)};
\end{scope}

\end{tikzpicture}}
\caption{Data augmentation around the known plans of one instance; the
horizontal axis is the depth $g$ in the search tree.}
\label{fig:augmentation}
\end{figure}

\Cref{fig:augmentation} shows an example with two known plans that share the prefix $\tuple{s_0, s_1}$. The frontier $F$ contains the states one event away from either plan, and the bounded A$^\star$ started from $F$ (dashed) finds a new plan of length $\beta$ and labels a nearby path as negative. Note that the depth $g$ of the state where this path is cut is still at most $\beta$: the path is labeled negative because $g + h > \beta$.

Finally, we truncate every negative trace $\sigma$ (both those in the input
dataset and those generated by the search) to its prefix $\sigma^{\leq\beta}$
of length $\beta$. 
A trace that is already bad within the \bound horizon stays bad regardless of what follows.
The removed actions occur after this point and
do not affect the label, so keeping them would only tie the learned automata to spurious late actions.
\subsection{Lifted Abstraction}
\label{sec:abstraction}

Automata learned directly on the augmented dataset would be tied to the object
names of one particular training instance, so this step turns each labelled trace
into one or more \emph{object-independent} words, over an alphabet depending only
on the domain (and, in the decomposed case, on a chosen tuple of types). 
Both abstractions only rename or remove actions of a trace. Hence, abstracting a trace and then expanding each action into its events gives the same result as expanding the trace into events and then abstracting it. We therefore define both abstractions directly on traces (\Cref{def:trace}).

We uniformly index both abstractions by a \deftitle{profile} $\theta$, i.e., a
(possibly empty) tuple of types of the domain, not necessarily distinct, writing
$\alpha_\theta$ for the corresponding abstraction. The empty profile $\theta = \tuple{}$ selects the
monolithic abstraction, while a non-empty profile selects the decomposed one.
The profile is also the key of the DFA map in
\Cref{fig:pipeline}: the monolithic approach is the degenerate collection of size
one keyed by $\tuple{}$, and the decomposed approach produces one dataset per
profile in a chosen finite set of profiles $\Theta$.

\noindent\textbf{Monolithic abstraction.}
The monolithic abstraction discards all parameters and keeps only the sequence of
lifted action names. It is defined directly, reusing the point-wise projection
$\lift$ of \Cref{def:trace}.

\begin{definition}[Monolithic abstraction]
\label{def:mono-abstraction}
The \deftitle{monolithic abstraction} of a trace $\sigma$ is
$\alpha_{\tuple{}}(\sigma) = \lift(\sigma)$, a word over the alphabet
$\Sigma_{\tuple{}} = A$ of action schemas of the domain.
\end{definition}

\noindent
Each trace yields a single abstract word, and the alphabet $A$ depends only on
the domain. The intuition is that the monolithic abstraction captures structure
in the \emph{sequences of lifted actions} a plan performs, while completely
disregarding which objects those actions are applied to.

\noindent\textbf{Decomposed abstraction.}
The decomposed abstraction instead \emph{focuses} on a specific tuple of objects
and observes how the trace looks from their perspective. Fix a non-empty profile $\theta = \tuple{\type{T}_1, \ldots, \type{T}_k}$, whose
types need not be distinct, and let
$\set(\theta) = \{\type{T}_1, \ldots, \type{T}_l\}$ be the set of types it
mentions, so that $l \leq k$.
Given a training instance with objects $O$, we consider every tuple of
distinct objects $\ctup = \tuple{\celem{1}, \ldots, \celem{k}} \in O^k$ that matches
the profile component-wise, $\ctup : \theta$; we call each such \ctup a \emph{candidate} tuple, 
since it is a candidate to be monitored. Distinctness ensures that every object
matches at most one position, keeping the renaming below well defined even when
a type repeats in $\theta$. For a fixed $\ctup$ we abstract a trace
in three moves: we drop the steps that do not involve any $\celem{i}$, we canonically
rename the objects that do occur, and we discard object identities altogether.

The renaming is a map $\rho_{\ctup}$ that sends each object $o \in O$ to a
canonical symbol:
\[
  \rho_{\ctup}(o) =
  \begin{cases}
    \type{T}_i
      & \text{if } o = \celem{i} \text{ for some } i \in \{1, \ldots, k\},\\[2pt]
    \byst{T}
      & \text{if } o \notin \ctup \text{ and } type(o) = \type{T} \in \set(\theta),\\[2pt]
    \anon
      & \text{if } type(o) \notin \set(\theta),
  \end{cases}
\]
so that each \emph{distinguished} object $\celem{i}$ receives the canonical name
$\type{T}_i$ of its position $i$ in the profile; every other object whose type
still appears in $\theta$ collapses to the single symbol $\byst{T}$ for its
type $\type{T}$ (its identity is irrelevant, only ``some other object of type
$\type{T}$'' matters); and every object of a type outside $\theta$ is anonymised
to $\anon$. We lift $\rho_{\ctup}$ to a ground action $a$ by keeping its lifted
name and renaming its arguments, writing
$\rho_{\ctup}(a) = \lift(a)\big(\tuple{\rho_{\ctup}(o) \mid o \in \args(a)}\big)$.

\begin{definition}[Decomposed abstraction]
\label{def:dec-abstraction}
Let $\theta$ be a non-empty profile and $\ctup : \theta$ a tuple of distinct
objects. The \deftitle{projection} of a trace $\sigma$ onto $\ctup$ is the
subsequence
\[
  \pi_{\ctup}(\sigma) \;=\;
  \tuple{\, \rho_{\ctup}(a) \;\mid\; a \in \sigma,\ \args(a) \cap \ctup \neq \emptyset \,},
\]
that retains, in order, exactly the steps having at least one distinguished
object among their parameters. The \deftitle{decomposed abstraction} of $\sigma$
with respect to $\theta$ over instance objects $O$ is the set
\[
  \alpha_\theta(\sigma) =
  \{ \pi_{\ctup}(\sigma) \mid \ctup \in O^k, \ctup : \theta,
       \ctup \text{ distinct}, \pi_{\ctup}(\sigma) \neq \tuple{} \}.
\]
\end{definition}

\noindent
Every word in $\alpha_\theta(\sigma)$ ranges over the alphabet $\Sigma_\theta$ of
renamed lifted actions: for each schema $a \in A$ with type signature
$\vec\tau_a$, a symbol of $\Sigma_\theta$ fills slot $j$ with $\type{T}_i$
(for some position $i$ with $\type{T}_i = \vec\tau_a[j]$), with
$\overline{\vec\tau_a[j]}$ when $\vec\tau_a[j] \in \set(\theta)$, or with $\anon$
otherwise, subject to at least one slot carrying a distinguished name
$\type{T}_i$ (so that the step is retained). Note that $\Sigma_\theta$ depends
only on the domain and on $\theta$, never on the concrete objects of the
instance: this is what makes the learned automata transferable across instances,
and it is why online we instantiate one automaton per object tuple matching
$\theta$ in the \emph{test} instance. The intuition is that the decomposed
abstraction focuses on a specific set of objects and describes their joint
behaviour, 
while all other objects are mapped to
$\byst{T}$ and $\anon$.

A small logistics-style example illustrates the decomposed abstraction with the
profiles $\theta = \tuple{\type{truck}}$ and $\theta' = \tuple{\type{truck},
\type{truck}}$. Abbreviating the schemas by their initials
($\texttt{dr}$, $\texttt{ld}$, $\texttt{tf}$, $\texttt{ul}$, $\texttt{dl}$ for
drive, load, transfer, unload, deliver), writing $\type{t}_i$ for
$\type{truck}_i$ and $T$ for type $\type{truck}$, the trace $\sigma$ and three
of its projections are
{\small
\[
  \begin{array}{@{}r@{\;}l@{}}
    \sigma: & \texttt{dr}(t_1,l_1,l_2)\;\; \texttt{ld}(p_1,t_1,l_2)\;\;
              \texttt{dr}(t_2,l_1,l_3)\\
            & \texttt{tf}(t_1,t_2,p_1)\;\; \texttt{dl}(p_1,l_3)\;\;
              \texttt{ul}(p_1,t_1,l_3)\\[2pt]
    \pi_{\tuple{t_1}}(\sigma): & \texttt{dr}(\type{T}_1,\anon,\anon)\;\;
              \texttt{ld}(\anon,\type{T}_1,\anon)\\
            & \texttt{tf}(\type{T}_1,\byst{T},\anon)\;\;
              \texttt{ul}(\anon,\type{T}_1,\anon)\\[2pt]
    \pi_{\tuple{t_2}}(\sigma): & \texttt{dr}(\type{T}_1,\anon,\anon)\;\;
              \texttt{tf}(\byst{T},\type{T}_1,\anon)\\[2pt]
    \pi_{\tuple{t_1,t_2}}(\sigma): & \texttt{dr}(\type{T}_1,\anon,\anon)\;\;
              \texttt{ld}(\anon,\type{T}_1,\anon)\\
            & \texttt{dr}(\type{T}_2,\anon,\anon)\;\;
              \texttt{tf}(\type{T}_1,\type{T}_2,\anon)\;\;
              \texttt{ul}(\anon,\type{T}_1,\anon)
  \end{array}
\]}
Since $\sigma$ mentions two trucks, $\theta$ admits the two singleton tuples
above and $\theta'$ the two ordered pairs $\tuple{t_1,t_2}$ and
$\tuple{t_2,t_1}$. Only $\texttt{dl}(p_1,l_3)$, which mentions no truck, is
dropped by all three projections; each $\texttt{dr}$ survives only where its
truck is distinguished, and locations and packages, whose types lie outside the
profile, are always anonymised to $\anon$. The step $\texttt{tf}(t_1,t_2,p_1)$
shows the benefit of a repeated profile: under $\theta$ the monitored truck receives
the canonical name $\type{T}_1$ while the other truck is mapped to the generic symbol
$\byst{T}$, so the partner's identity is lost and no singleton profile can
distinguish a transfer to the truck that later unloads from a transfer to any
other. Under $\theta'$ both roles stay distinguished, giving
$\texttt{tf}(\type{T}_1,\type{T}_2,\anon)$ and keeping this dependency.
This is the kind of joint behaviour we expect the decomposed abstraction to
capture and the monolithic one, which retains no object information at all, to
miss.

\noindent\textbf{From abstractions to datasets.}
Applying the chosen abstraction to the whole augmented dataset yields the
object-independent dataset(s) fed to the preparation step. Each abstract word
\emph{inherits the label} (positive or negative) of the trace it comes from. For
the monolithic abstraction this produces a single dataset keyed by $\tuple{}$;
for the decomposed abstraction we obtain, for each profile $\theta \in \Theta$,
one dataset pooling $\alpha_\theta(\sigma)$ over all traces $\sigma$, with
duplicate words merged within each label. Which profiles are actually used is a
design choice of the instantiation; we detail ours in the experimental
evaluation.

Assigning the label of a trace to all its projections is an over-approximation.
A negative trace is bad for some global reason, but its projection onto a tuple $\ctup$ whose objects
were unrelated to that reason may coincide with the projection of a genuinely
good trace, so the same abstract word can be produced both as positive and as
negative. 
Therefore, we rely on the conflict-analysis of the
preparation step (next section) to resolve these collisions conservatively
by keeping such words positive, thereby favouring under-pruning over incorrectly
pruning good behaviour.

\subsection{Data Preparation and Automata Learning}
\label{sec:preparation}

We write $D_\theta = (P_\theta, N_\theta)$, with $P_\theta, N_\theta \subseteq
\Sigma_\theta^\ast$, for the labelled dataset the abstraction step delivers for
profile $\theta \in \Theta$. The \emph{preparation} step turns $D_\theta$ into the
sample fed to the automata learner through two operations, prefix-closure and
conflict analysis, after which we invoke RPNI with inverted labels.

\noindent\textbf{Prefix-closure.}
Any prefix of a good behaviour is itself a good behaviour, so we close the
positive set under prefixes. Writing $u \preceq w$ for ``$u$ is a prefix of
$w$'', we set $P_\theta \leftarrow \mathrm{Pref}(P_\theta)$ where
$\mathrm{Pref}(S) = \{\, u \mid \exists\, w \in S,\ u \preceq w \,\}$ contains,
for every $w \in S$, all of its prefixes, including the empty word $\tuple{}$ and
$w$ itself. Under the label inversion below, including $\tuple{}$ forces the
initial state of the learned automaton to be non-accepting, i.e., the empty
prefix is never pruned.

\noindent\textbf{Conflict analysis.}
A single abstract word may appear in both $P_\theta$ and $N_\theta$, either
because of the over-approximation inherent in the decomposed abstraction or because prefix-closure has just added a positive
prefix that coincides with a negative word. We resolve every such collision in
favour of the positive label, setting $N_\theta \leftarrow N_\theta \setminus
P_\theta$ \emph{after} prefix-closure, so that the freshly added prefixes also
take precedence. Keeping conflicts positive is the conservative choice: it
favours under-pruning over the risk of pruning genuinely good behaviour.

\noindent\textbf{Learning with inverted labels.}
On the prepared dataset $(P_\theta, N_\theta)$ we run an off-the-shelf
implementation of the RPNI automata-learning algorithm. Online we will prune a search node
as soon as we are \emph{certain} that its abstract prefix lies on a negative
trace, so we want an automaton that \emph{accepts} exactly those words. We
therefore invert the two labels, passing the negative words $N_\theta$ to RPNI
as its positive examples and the positive words $P_\theta$ as its negative
examples. The resulting DFA $\mathcal{A}_\theta$ then recognises exactly the
language to prune: acceptance of an abstract prefix is the pruning signal used
by the planner. Performing this for every $\theta \in \Theta$ yields the finite
map from profiles to DFAs (keyed by $\tuple{}$ in the monolithic case) that
concludes the offline phase of \Cref{fig:pipeline}.

\section{Online Monitoring and Pruning}
\label{sec:monitoring}

Online we \emph{monitor} the search of an off-the-shelf heuristic-search
planner: as each new node is generated, 
we advance a set of monitors, i.e., copies of the learned automata, 
on the abstraction of the action that produced it, and discard the node as soon as any monitor reaches an accepting state.
A single procedure covers both approaches, the monolithic one being the degenerate case $\Theta = \{\tuple{}\}$.

Fix the test instance with objects $O$. Each profile $\theta \in \Theta$ is
instantiated on every tuple of distinct objects matching it, so the set of
\deftitle{monitors}
is $
\mathcal{M}
= \{\, (\theta, \ctup) \mid \theta
\in \Theta,\ \ctup \in O^{|\theta|},\ \ctup : \theta,\ \ctup \text{ distinct}
\,\}$, the single 
monitor
$(\tuple{}, \tuple{})$ in the monolithic case. Every
monitor
$(\theta, \ctup)$ runs a private copy of the DFA $\mathcal{A}_\theta =
(Q_\theta, \Sigma_\theta, \delta_\theta, q_0^\theta, F_\theta)$ learned for its
profile, and every search node carries a \deftitle{monitoring state} $m :
\mathcal{M} \rightharpoonup \bigcup_\theta Q_\theta$, 
a partial map sending a monitor to the current state of its automaton. A monitor \emph{absent} from $m$ is taken to be in its initial state $q_0^\theta$, so the root node carries the empty map and an entry is added only when the corresponding monitor makes its first transition; since only the monitors whose tuple shares an object with $\args(a)$ step on a ground action $a$, the per-expansion overhead is proportional to the number of monitors a given action reaches rather than to the combinatorially many tuples matching $\Theta$.

The abstractions of \Cref{def:mono-abstraction,def:dec-abstraction} map a whole
trace to a word, whereas online we feed one ground action at a time, so we use
their per-step form: for 
a monitor 
$(\theta, \ctup)$ and a ground action $a$,
the \deftitle{step letter} $\lambda_{\theta, \ctup}(a)$ is the lifted name
$\lift(a)$ if $\theta = \tuple{}$, the renamed action $\rho_{\ctup}(a) \in
\Sigma_\theta$ if $\theta \neq \tuple{}$ and $\args(a) \cap \ctup \neq
\emptyset$, and $\bot$ otherwise, marking a step the abstraction \emph{drops}.
Feeding $\lambda_{\theta, \ctup}$ the actions of a plan prefix in order and
ignoring the $\bot$ steps reproduces exactly the batch abstraction
$\alpha_\theta$ of that prefix, so monitoring a prefix and abstracting it
coincide.

Monitoring plugs into the planner's successor generation. Whenever a successor
is generated from a parent with monitoring state $m$ by applying a ground action
$a$, we copy $m$ and advance every 
monitor
with $\lambda_{\theta, \ctup}(a) \neq \bot$, reading its state from the map (or $q_0^\theta$ if absent) and
stepping $\delta_\theta$. When RPNI returned a \emph{partial} transition
function with no edge for that letter out of the current state, we
\emph{complete} the DFA with a self-loop and the 
monitor
keeps its state: this
is a deliberate choice,
since in this way an automaton never reaches an accepting state, and thus never prunes, through a transition that was not learned from the data.
As soon as a monitor
enters an accepting state $F_\theta$ the
planner discards the successor before enqueuing it; otherwise the updated map is
attached to the surviving successor, and everything else about the search (the
heuristic, the open list, the goal test) is left untouched. Pseudo-code is in the appendix (\Cref{alg:monitor}).

The procedure is sound: monitoring only discards
successors before they are enqueued, so any plan the planner returns is exactly
as valid as without monitoring. However, completeness is not preserved: since
$\mathcal{A}_\theta$ is learned from a finite sample, it may accept a
state that a genuine positive trace also reaches, pruning a node that would have
led to a valid plan.

\begin{figure*}[t]
  \centering

  \begin{minipage}[t]{0.62\textwidth}
    \vspace{0pt}
    \centering
    \small
    \setlength{\tabcolsep}{4pt}
      \begin{tabular}{llrrrr}
    \toprule
    Benchmark & Split & Instances & Baseline & Monolithic & Decomposed \\
    \midrule
    \multirow{2}{*}{Kitting} & same size & 60 & 57 & 59 & \textbf{60} \\
     & generalized & 187 & 48 & \textbf{187} & \textbf{187} \\
    \midrule
    \multirow{2}{*}{\majsp} & same size & 41 & 24 & \textbf{41} & \textbf{41} \\
     & generalized & 60 & 0 & 0 & \textbf{45} \\
    \midrule
    \multirow{2}{*}{Matchcellar} & same size & 63 & \textbf{63} & \textbf{63} & \textbf{63} \\
     & generalized & 40 & 8 & 32 & \textbf{40} \\
    \midrule
    \multirow{2}{*}{T-Plant-Watering} & same size & 22 & 14 & 14 & \textbf{15} \\
     & generalized & 48 & 12 & 12 & \textbf{21} \\
    \bottomrule
  \end{tabular}
  \label{tbl:coverage}

  \end{minipage}%
  \hfill
  \begin{minipage}[t]{0.35\textwidth}
    \vspace{0pt}
    \centering
    \includegraphics[width=\linewidth]{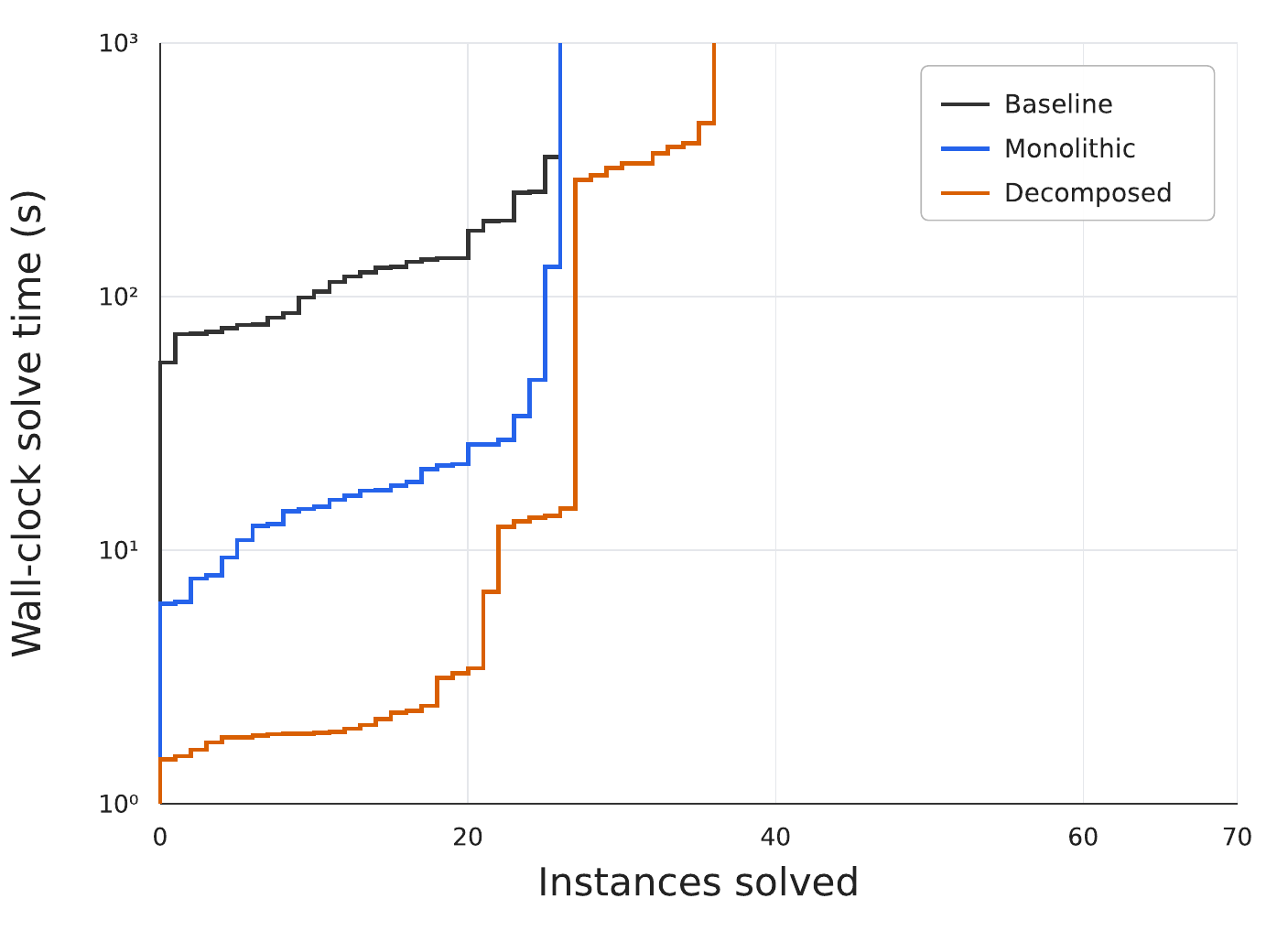}
  \end{minipage}

  \caption{Coverage table for all domains and cactus plot for T-Plant-Watering, where we report execution time as a function of the cumulative number of problems solved (sorted by execution time), combining both same size and generalized instances.}
  \label{fig:coverage}
\end{figure*}

\section{Experimental Evaluation}
We implemented our approach in Python and used the Unified Planning library~\cite{upf} as the modeling framework. 
Our planner relies on an off-the-shelf temporal planner \tamerlite\footnote{https://github.com/fbk-pso/tamerlite/}~\cite{tamer},
and optionally accepts a set of DFAs for monitoring the search as described above.
For automata learning with RPNI, we use the Python library AALpy~\cite{aalpy}.

We consider four temporally expressive benchmarks in our experimental analysis~\cite{cushing}. Three are widely used in the literature: \majsp, Kitting, and Matchcellar~\cite{LaFarciola25ECAI, Brugnara25, Cardellini25}.
\majsp{} consists of scheduling a fleet of agents to transport items between machines. 
Kitting requires robots to gather components from various locations to assemble a kit and deliver it in sync with a human operator. 
Both domains require ICE.
In Matchcellar, a set of fuses have to be mended while a match is lit to provide light. 
We also consider T-Plant-Watering, introduced in~\cite{Micheli26}
as a temporally extended version of the Plant-Watering domain~\cite{plant-watering}. 
We slightly modify the plant positions and add an additional agent to make the instances more challenging. 

For all domains, we use smaller instances for training. We build an initial dataset of positive and negative traces using the reinforcement learning framework of \cite{Brugnara25} to obtain high-quality solutions and then apply the data augmentation procedure described earlier in this paper. The only exception is T-Plant-Watering, where we generate the initial dataset by solving the training instances directly with the planner and rely solely on data augmentation to produce additional positive and negative traces. 
This is because we considered a more challenging version of the benchmark, for which the reinforcement learning framework is unable to solve all training instances.

We run the augmentation procedure with \hmax as admissible heuristic and a timeout of 10 minutes on every training instance; whenever more negative traces are generated than needed, we retain the shortest 150{,}000 of them, uniformly distributed over the training problems. When a problem has fewer negatives than its share, the remaining budget is filled by randomly sampling from the other problems. We then perform data preparation and automata learning on the resulting datasets, obtaining the DFAs used for monitoring.
Since the RL framework can produce substantially different traces under different seeds, and the sampling of negatives is also randomized, planning results may be sensitive to the seed used to generate the dataset. 
However, given a dataset of traces, our approach learns pruning rules that capture its patterns. Determining the best way to build the initial dataset is left for future work.

We evaluate our planner by comparing monolithic and decomposed abstractions against the \tamerlite\ baseline. Throughout the experiments, we use weighted $A^*$ with $w = 0.8$ and \hadd as the heuristic. We use \hadd because it is the best-performing heuristic for temporal numeric planning currently implemented in \tamerlite.
We test on instances of the same size as training (held out from the training set) and on larger instances, to assess generalization.

We run all experiments on a server with four AMD EPYC 9634 84-core processors, with a time limit of 600\,s and a memory limit of 20\,GB per planning run.
Benchmarks and code are publicly available~\cite{AdditionalMaterial}, and further results are in the appendix.

\Cref{fig:coverage} reports, for each domain, the number of test instances solved by the \tamerlite baseline (without pruning) and by our approach with the DFAs learned under each of the two abstractions, together with a cactus plot for T-Plant-Watering.
For the \emph{decomposed} approach, we select domain-specific profiles.
For Kitting, we monitor \tuple{\type{robot},\type{kit}} and \tuple{\type{index}}.
The former captures which robot assembles which kit, the latter the order in which kit parts are assembled.

In \majsp, we select only the \tuple{\type{robot}} profile, as it captures the repeated pattern of a robot operating independently and in parallel to others.
In Matchcellar, we use the \tuple{\type{match},\type{match}} profile, which captures the dependency between pairs of matches: once a match has been lit, another one should not be lit until the first has been extinguished.
Finally, in T-Plant-Watering, we use the \tuple{\type{agent},\type{pump}} profile, which captures the behaviour of each individual agent, namely whether it is assigned to watering a plant or opening a pump.

Online monitoring of pruning DFAs introduces only a low computational overhead (see appendix).
In some domains, such as Kitting and Matchcellar, the monolithic abstraction alone already solves substantially more instances than the baseline (e.g., Kitting's generalized split goes from 48 to 187 out of 187 solved). 
Hence, the sequence of lifted action names alone already encodes bad patterns worth pruning.

As expected, the results for the decomposed abstraction are better, especially in terms of generalization. In \majsp, multiple robots can act in parallel: this behaviour is well captured by the \tuple{\type{robot}} profile (45 out of 60 generalized instances solved), while the monolithic abstraction gets confused and its rules fail to generalize at all (0 solved, same as the baseline). Similarly, in T-Plant-Watering we have multiple agents performing different tasks at different positions in a grid world: projecting traces onto agent-pump pairs allows for extracting this decomposed behaviour, whereas looking only at the entire sequence of lifted actions, without any parameters, seems random. 

Finally, selecting the most effective profiles is itself a challenging problem. In this paper, we choose them manually based on our intuition, although these choices are not guaranteed to be optimal. Automatically identifying the best combination of profiles, for example by predicting their impact on search, is an interesting direction for future work.

\section{Conclusion}

In this paper, we presented a framework that learns pruning rules for temporal planning, expressed as collections of DFAs, from a dataset of positive and negative planning traces. We defined two object-abstractions that make learned automata lifted: a \emph{monolithic} one, which retains only the sequence of lifted action names, and a \emph{decomposed} one, which projects traces onto a chosen tuple of object types (\emph{profile}).
The learned DFAs accept exactly the behaviours to prune, and are instantiated and monitored online alongside a heuristic-search planner. 
We experimentally showed the effectiveness and the generalization capability on a variety of temporally expressive benchmarks.
Although pruning trades completeness for efficiency, our results show that our framework learns and exploits recurring structure in temporal planning domains, substantially reducing search effort while generalizing to unseen instances.

Selecting the most suitable profile is a promising direction for future research. 
Moreover, our pruning rules are goal-independent, which may limit their effectiveness in domains where the initial configuration or goal strongly influences whether a pattern is beneficial or detrimental. 
Incorporating such problem-specific information is another promising avenue for future work.

\section*{Acknowledgments}
This work has been supported by the STEP-RL project funded by the European Research Council under GA n. 101115870.
This work has been carried out while Alessandro La Farciola was enrolled in the Italian National Doctorate on Artificial Intelligence run by Sapienza University of Rome in collaboration with Fondazione Bruno Kessler.

\bibliography{ref}

\appendix
\onecolumn
\setcounter{topnumber}{9}
\renewcommand{\topfraction}{0.95}
\renewcommand{\textfraction}{0.05}
\renewcommand{\floatpagefraction}{0.8}
\makeatletter
\setlength{\@fptop}{0pt}
\setlength{\@fpsep}{24pt plus 4pt}
\setlength{\@fpbot}{0pt plus 1fil}
\makeatother
\setlength{\floatsep}{24pt plus 4pt}
\setlength{\textfloatsep}{24pt plus 4pt}

\begin{center}\LARGE\bf Appendix\end{center}
\suppressfloats[t]
\vspace{0.2in}
\section{Online Monitoring and Pruning}

\Cref{alg:monitor} is the monitoring hook that plugs into the planner's
successor generation. Whenever a successor is generated from a parent with
monitoring state $m$ by applying a ground action $a$, we call
$\Call{UpdateMonitors}{m, a}$. It copies $m$ and advances every monitor not dropped on
$a$, reading its state from the map (or the initial state $q_0^\theta$ if absent) and stepping
$\delta_\theta$, or self-looping when the transition is undefined. The moment any
monitor enters an accepting state $F_\theta$ it reports \textsc{Prune}, and the
planner discards the successor before enqueuing it; otherwise it returns the
updated map, attached to the surviving successor. Everything else about the
search (the heuristic, the open list, the goal test) is left untouched.

Although \Cref{alg:monitor} loops over the whole set $\mathcal{M}$, the guard
$\lambda_{\theta, \ctup}(a) \neq \bot$ restricts it to the monitors $a$ actually
touches: the single monolithic monitor, or the decomposed ones whose tuple
$\ctup$ shares an object with $\args(a)$. We exploit this to \emph{lazily}
initialise the monitoring state: an untouched monitor has no entry in $m$ and is
never enumerated, so the per-expansion overhead is proportional to the number of
monitors a given action reaches rather than to the combinatorially many tuples
matching $\Theta$.

\begin{center}
\begin{minipage}{0.5\linewidth}
\begin{algorithm}[H]
\caption{Monitoring successor generation}
\label{alg:monitor}
\scriptsize
\algsetstretch
\begin{algorithmic}[1]
  \Procedure{UpdateMonitors}{$m$, $a$}
    \State{$m' \gets$ \Call{Copy}{$m$}}
    \ForAll{$(\theta, \ctup) \in \mathcal{M}$ with $\lambda_{\theta, \ctup}(a) \neq \bot$}
      \State{$\ell \gets \lambda_{\theta, \ctup}(a)$}
      \State{$q \gets m'[(\theta, \ctup)]$ if defined else $q_0^\theta$}
      \If{$\delta_\theta(q, \ell)$ is defined}
        \State{$q \gets \delta_\theta(q, \ell)$}
      \EndIf\Comment{else self-loop: $q$ unchanged}
      \State{$m'[(\theta, \ctup)] \gets q$}
      \If{$q \in F_\theta$}
        \State{\Return{$\tuple{\textsc{Prune}, m'}$}}
      \EndIf
    \EndFor
    \State{\Return{$\tuple{\textsc{Keep}, m'}$}}
  \EndProcedure
\end{algorithmic}
\end{algorithm}
\end{minipage}
\end{center}

\section{Extra Experimental Evaluation}

This section complements the experimental evaluation of the main paper with additional results. We first present cactus and scatter plots comparing our pruning techniques against the \tamerlite baseline across all benchmark domains. We then report an ablation study of the proposed data augmentation procedure, together with additional statistics on the learned automata.

\begin{table*}[t]
  \centering
  \caption{Ablation Study: coverage results for pruning rules learned with and without data augmentation.}
  \label{tab:planning-data-augmentation-hadd}
  \footnotesize
  \setlength{\tabcolsep}{4pt}
  \renewcommand{\arraystretch}{1.08}
  \begin{tabular}{llrrrrr}
    \toprule
    Benchmark & Split & Instances & \multicolumn{2}{c}{Monolithic} & \multicolumn{2}{c}{Decomposed} \\
    \cmidrule(lr){4-5}\cmidrule(lr){6-7}
     & & & Without & With & Without & With \\
    \midrule
    \multirow{2}{*}{Kitting} & same size & 60 & 59 & 59 & \textbf{60} & \textbf{60} \\
      & generalized & 187 & \textbf{187} & \textbf{187} & 170 & \textbf{187} \\
    \midrule
    \multirow{2}{*}{\majsp} & same size & 41 & \textbf{41} & \textbf{41} & \textbf{41} & \textbf{41} \\
      & generalized & 60 & 0 & 0 & 28 & \textbf{45} \\
    \midrule
    \multirow{2}{*}{Matchcellar} & same size & 63 & \textbf{63} & \textbf{63} & \textbf{63} & \textbf{63} \\
      & generalized & 40 & 36 & 32 & \textbf{40} & \textbf{40} \\
    \bottomrule
  \end{tabular}
\end{table*}

\begin{table*}[t]
  \centering
  \caption{Automata learning statistics with and without data augmentation. Time is measured in seconds; state and transition counts for decomposed methods are summed over component automata.}
  \label{tab:automata-learning-data-augmentation}
  \footnotesize
  \setlength{\tabcolsep}{4pt}
  \renewcommand{\arraystretch}{1.08}
  \begin{tabular}{llrrrrrr}
    \toprule
    Benchmark & Automaton & \multicolumn{2}{c}{Time (s)} & \multicolumn{2}{c}{States} & \multicolumn{2}{c}{Transitions} \\
    \cmidrule(lr){3-4}\cmidrule(lr){5-6}\cmidrule(lr){7-8}
     & & Without & With & Without & With & Without & With \\
    \midrule
    \multirow{2}{*}{Kitting} & Monolithic & 33.25 & 20.59 & 282 & 260 & 1002 & 889 \\
     & Decomposed & 152.76 & 154.58 & 88 & 73 & 300 & 238 \\
    \midrule
    \multirow{2}{*}{\majsp} & Monolithic & 36.09 & 58.09 & 192 & 283 & 726 & 933 \\
     & Decomposed & 98.24 & 196.18 & 56 & 48 & 177 & 160 \\
    \midrule
    \multirow{2}{*}{Matchcellar} & Monolithic & 26.38 & 111.64 & 5 & 5 & 10 & 10 \\
     & Decomposed & 1021.70 & 3780.48 & 8 & 8 & 16 & 16 \\
    \midrule
    \multirow{2}{*}{T-Plant-Watering} & Monolithic & \textemdash & 45.19 & \textemdash & 77 & \textemdash & 750 \\
     & Decomposed & \textemdash & 351.85 & \textemdash & 69 & \textemdash & 1124 \\
    \bottomrule
  \end{tabular}
\end{table*}

\paragraph{Plots}

\Cref{fig:kitting-extra,fig:majsp-extra,fig:matchcellar-extra,fig:tplant-extra} report, for each domain, a cactus plot together with per-instance scatter plots comparing (1) expanded states, (2) wall-clock solving time, and (3) plan length (solution quality) between the \tamerlite baseline and our pruning techniques, considering both same-size and generalized instances. In every scatter plot, points below the diagonal indicate improvements over the baseline, while the TO and UN margins denote instances that timed out or were reported unsolvable because of pruning, respectively.
Across all domains, both the cactus plots and the scatter plots consistently show that our proposed abstractions reduce search effort and solving time. Moreover, across all case studies, we never observed excessive pruning causing an instance to become unsolvable within the allotted timeout.

\paragraph{Monitoring Overhead}
The expanded-states and solving-time scatter plots (left and middle plots of the bottom row in \Cref{fig:kitting-extra,fig:majsp-extra,fig:matchcellar-extra,fig:tplant-extra}) give an indirect measure of the cost of monitoring the learned automata.
Both axes are logarithmic, so the vertical distance of a point from the diagonal is the factor by which pruning changes the baseline value on that instance.
In every domain and for both abstractions, the two plots have almost the same shape: an instance on which pruning expands a given factor fewer states is solved faster by roughly the same factor.
Therefore, the planner spends about the same time to expand the same states with and without monitoring.
If stepping the monitors on each successor were expensive, the points of the solving-time plot would lie systematically closer to (or above) the diagonal than the corresponding points of the expanded-states plot, which we do not observe.
This agrees with the design of the monitor (\Cref{alg:monitor}): for each successor, only the monitors whose object tuple shares an object with the applied action take one DFA transition, and monitors that no action has touched are never enumerated.
The solving times with monitoring also reflect another factor: pruned successors are discarded before their heuristic is computed, so the time saved on heuristic evaluations partly offsets the time spent stepping the monitors.

\paragraph{Results per Domain}
In Kitting (\Cref{fig:kitting-extra}), both abstractions are highly effective and achieve comparable reductions in expanded states and solving time. Looking at plan quality (right plot of the bottom row), both abstractions also tend to produce shorter plans than the baseline, with only a few exceptions for the monolithic abstraction. This effect becomes more pronounced on more difficult instances, where the decomposed abstraction yields substantial improvements. The same trend is observed for instances that the baseline fails to solve within the timeout (TO margin).
In \majsp (\Cref{fig:majsp-extra}), the decomposed abstraction is the only approach able to solve generalized instances. Consequently, its scatter plots include additional points corresponding to these harder instances, which naturally exhibit longer plans than those solved by the monolithic abstraction.
In Matchcellar (\Cref{fig:matchcellar-extra}), both abstractions consistently reduce the number of expanded states and solving time with respect to the baseline, with the decomposed abstraction providing the largest gains. No improvement in plan quality is observed, however, since the baseline already finds the shortest plans in this domain, which are matched by both abstractions.
A similar trend is observed in T-Plant-Watering (\Cref{fig:tplant-extra}): the decomposed abstraction consistently outperforms the monolithic one in terms of search effort and runtime, although neither abstraction improves upon the baseline in terms of plan quality.
However, the target of this paper is to reduce search effort, pruning the search space to find a solution and thereby increase coverage, rather than to improve plan quality.
Learning pruning rules that target plan quality (or optimality) is an interesting direction for future work.

\paragraph{Ablation Study}

We performed an ablation study of the data augmentation procedure described in the paper. In particular, for the three domains whose initial dataset we first constructed using the reinforcement learning approach (Kitting, \majsp, and Matchcellar), we repeated dataset preparation and automata learning, and evaluated planning, both with and without data augmentation.
\Cref{tab:planning-data-augmentation-hadd} reports the resulting coverage for both abstractions. Data augmentation helps the decomposed abstraction reach its best performance, without ever degrading it, while it is less effective for the monolithic abstraction, causing a small reduction in performance in only one case. This is because, in most cases, the monolithic abstraction was already saturating the test set even without augmentation, meaning that the non-augmented data was already sufficient to capture the pruning behaviour; the decomposed abstraction, in contrast, fundamentally relies on the additional data to correctly learn the most effective pruning rules.

Finally, \Cref{tab:automata-learning-data-augmentation} reports additional statistics on the learned automata, including the number of states, transitions, and learning time (in seconds). Although the decomposed abstraction consistently requires longer learning times, primarily because of the additional projection phase preceding automata learning, it also yields substantially smaller automata than the monolithic abstraction. The resulting reduction in automaton size likely contributes to the improved pruning performance and generalization observed in our experiments. Moreover, data augmentation consistently reduces the size of the learned automata, with the only exception being the monolithic abstraction in \majsp.

\begin{figure*}[p]
  \centering
  \input{appendix/kitting_plots}
\end{figure*}

\begin{figure*}[p]
  \centering
  \input{appendix/majsp_plots}
\end{figure*}

\begin{figure*}[p]
  \centering
  \input{appendix/matchcellar_plots}
\end{figure*}

\begin{figure*}[p]
  \centering
  \input{appendix/t_plant_watering_plots}
\end{figure*}

\end{document}